\documentclass[11pt,a4paper]{article}
\usepackage[preprint]{acl}
\usepackage{times}
\usepackage[T1]{fontenc}
\usepackage[utf8]{inputenc}
\usepackage{microtype}
\usepackage{graphicx}
\usepackage{booktabs}
\usepackage{amsmath}

\newcommand{\dg}{\textsuperscript{\textdagger}}
\newcommand{\ns}{\textsuperscript{\,ns}}
\newcommand{\ci}[1]{{\scriptsize\,[$#1$]}}

\title{When Does Merging by Language Help?\\
Translated Copies in Multilingual Retrieval Evaluation}

\author{
  Ahsanul Karim Raiyan \\
  {\normalfont\small\texttt{ahsanul.raiyan@northsouth.edu}}
  \And
  Oishee Debnath \\
  {\normalfont\small\texttt{oishee.debnath.2311383@northsouth.edu}}
  \AND
  Raiyan Ahmed \\
  {\normalfont\small\texttt{raiyan.ahmed13@northsouth.edu}}
  \And
  Sayed Ashraful Islam Opin \\
  {\normalfont\small\texttt{sayed.opin@northsouth.edu}}
  \AND
  Mohammed Rayyanul Haque \\
  {\normalfont\small\texttt{rayyanul.haque.241@northsouth.edu}}
  \And
  Ibne Farabi Shihab \\
  {\normalfont\small\texttt{ibnfarabishihab@gmail.com}}}

\begin{document}
\maketitle
\begin{abstract}
Dense multilingual retrievers often prefer documents in the language of the query, and corrections for this bias are often tested on translated collections, where every language holds a copy of the answer. We ask how much a result on such data depends on the copies. Our probe is a classic baseline without parameters: rank each language separately and merge the lists in turn. Across seven encoders, this merge improves nDCG@20 over cosine on two fully translated pools, where it is also significantly ahead of the best tuned correction in nine of 14 cases, but it loses to the best correction by 6 to 15 points on two pools of parliamentary speeches. We then delete translated copies from the two translated pools and change nothing else. With one copy left, the merge falls behind the best correction in all 14 cases. Its gain over cosine shrinks in all 14 too, but it falls below cosine in only two, where we had predicted at least ten. A softer merge that uses scores depends much less on the copies. Papers on language bias should therefore report this baseline, how many languages hold an answer, and results with a single copy.
\end{abstract}

\section{Introduction}

\begin{figure}[t]
\centering
\includegraphics[width=\columnwidth]{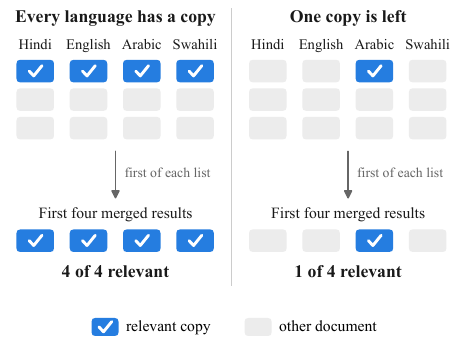}
\caption{Why copies favor equal shares, shown on an invented example. Each column ranks the documents of one language; the merge takes the first of each list, then the second. Left: every language holds a copy of the answer and ranks it first, so the first four results are all relevant. Right: one copy is left, and three of the four slots go to languages that hold nothing relevant.}
\label{fig:example}
\end{figure}

A dense retriever that searches documents in many languages tends to return those in the language of the query, even when equally relevant documents exist in others. With mE5-large \citep{wang2024multilingual} on a ten-language Belebele pool \citep{bandarkar2024belebele}, 69\% of the top 20 results are in the query's language, which holds only 10\% of the documents. Several recent methods reduce this preference by changing the embeddings or the scores \citep{ghorbanpour2026retrieval,jang2026shift,kim2026langsae}. We call any such change a \emph{correction}.

Corrections are often tested on translated data, such as Belebele and XQuAD. This is a sensible place to measure language preference: each passage exists in every language with the same meaning, so a gap between languages is hard to explain by content. The same property may favor any method that spreads results evenly. Consider a question in Hindi over the ten-language Belebele pool. The passage that answers it is present ten times, once per language, and all ten copies count as relevant. Now rank each language separately and merge the ten lists in turn, taking the first result of each, then the second, and so on. If each list starts with its own copy, the first ten merged results are all correct. The merge has not compared a single score across languages; it has given every language an equal share, and here an equal share is the right answer (Figure~\ref{fig:example}, left).

Natural collections offer no such guarantee. A topic debated in the European Parliament \citep{yang2023multieup} has relevant speeches in some languages and none in others, so equal shares spend result slots on languages that hold nothing relevant (Figure~\ref{fig:example}, right). If this intuition is right, how good the merge looks should depend on how many languages hold an answer, and on whether the query's own language is one of them. Both can be changed by experiment, by deleting copies from a translated pool.

We use this merge, a classic technique that we call \emph{partition-merge}, as a probe. We first compare it with plain cosine and with up to six corrections, using seven encoders on seven pools. We then delete copies from the two fully translated pools, leaving the queries, the encoders and all other documents as they were. The answer has three parts. On the translated pools, partition-merge beats cosine for all seven encoders, and it is significantly ahead of the best tuned correction in nine of 14 cases. On two pools of parliamentary speeches it loses to the best correction for all seven encoders. Deleting copies reproduces this reversal within the translated pools themselves (Figure~\ref{fig:removal}), although it explains the natural pools only in part.

This paper is an evaluation audit and proposes no new method. Its contributions are:
\begin{itemize}
\item \textbf{A merging baseline on seven pools}, compared with corrections that are tuned for every encoder and pool (Section~\ref{sec:merging}).
\item \textbf{A copy-removal test} that isolates the effect of translated copies. Three of its four advance predictions held and one failed (Section~\ref{sec:removing}).
\item \textbf{A comparison with an earlier result} that seemed to contradict ours: equal shares raise Hits@20 in all cases with two languages, and in fewer with ten or eleven (Section~\ref{sec:numlang}).
\item \textbf{Three reporting recommendations} that need no new data (Section~\ref{sec:discussion}).
\end{itemize}

\section{Related Work}

\paragraph{Correcting same-language preference.} Multilingual encoders tend to rank documents in the query's language above relevant documents in other languages \citep{yang2024language,jang2026shift,ghorbanpour2026retrieval}. Several methods reduce this preference without retraining the encoder. \citet{libovicky2020neutrality} subtract the mean vector of each language. SHIFT \citep{jang2026shift} subtracts a language offset, estimated from translation pairs, from the document vectors. LangSAE \citep{kim2026langsae} suppresses language features found by a sparse autoencoder. \citet{ghorbanpour2026retrieval} steer queries along a direction derived from the disagreement between languages. LEACE \citep{belrose2023leace} erases a concept from embeddings in closed form; we apply it to language identity. The papers on SHIFT, LangSAE and steering all evaluate on translated data, and two of them add a natural collection. None reports a baseline that merges per-language rankings.

\paragraph{Merging per-language rankings.} Ranking each language separately and merging the lists is a classic technique \citep{lawrie2023neural}, not a contribution of this paper. \citet{amiraz2025crosslingual} retrieve equal numbers of English and Arabic passages and improve Hits@20 on a pool in which each document exists in only one of the two languages. Equal shares can therefore help without any translated copies, which a simple reading of our explanation would not predict. Their setting has two languages; ours have three to 24. Our experiments vary the number of languages to test whether it accounts for the difference (Section~\ref{sec:removing}). In a different task, routing English requests, \citet{bodner2026labelfree} finds that evening out how often each option is chosen hurts when the true distribution is skewed.

\paragraph{What relevance labels assume.} An answer in LAReQA \citep{roy2020lareqa} counts as correct in every language in which it appears. The same paper also leaves one correct answer in the pool to study language bias. Belebele \citep{bandarkar2024belebele} supports the same construction with fully translated passages. Multi-EuP \citep{yang2023multieup} and the NeuCLIR collections \citep{lawrie2024neuclir,lawrie2025neuclir} keep documents in their original language. The authors of LangSAE and MLAIRE state that parallel data may not represent real multilingual collections \citep{kim2026langsae,jang2026mlaire}. We measure what this caveat means for one concrete comparison, merging against corrections, and test one property that could cause it.

\section{Audit Design}

We rank the same candidates with the same embeddings and change only the ranking method. Every method is compared with plain cosine and with \emph{partition-merge}. The first part compares methods on seven pools; the second edits two of these pools, so that only the number and the place of the relevant copies change.

\begin{table*}[t]
\centering\small
\begin{tabular}{@{}lrrrrrr@{}}
\toprule
 & & & \multicolumn{2}{c}{Test set} & \multicolumn{2}{c}{Where the answers are}\\
\cmidrule(lr){4-5}\cmidrule(l){6-7}
Pool & Languages & Documents & Queries & Groups & \shortstack[r]{Languages with an\\answer, mean} & \shortstack[r]{Queries with an answer\\in their own language}\\
\midrule
\emph{Parallel}\\
Belebele & 10 & 4,880 & 7,130 & 390 & 10.0 of 10 & 100\%\\
XQuAD-R & 11 & 13,014 & 10,472 & 952 & 11.0 of 11 & 100\%\\
MLQA-R\dg & 7 & 218,999 & 33,767 & 9,272 & 3.7 of 7 & 100\%\\
\midrule
\emph{Natural}\\
NeuCLIR\dg & 3 & 75,000 & 336 & 84 & 2.8 of 3 & 71\%\\
Multi-EuP\dg & 24 & 27,212 & 18,101 & 674 & 9.0 of 24 & 38\%\\
Multi-EuP-23\dg & 24 & 18,942 & 15,506 & 626 & 7.8 of 24 & 33\%\\
\midrule
\multicolumn{7}{@{}l}{\emph{Own-language relevance by construction}}\\
MIRACL-Mix & 6 & 150,000 & 2,338 & 2,338 & 1.0 of 6 & 100\%\\
\bottomrule
\end{tabular}
\caption{The seven pools differ in how many languages hold an answer, that is, a relevant document, and in how often the query's own language is one of them. Groups are the independent units of the bootstrap: passages, topics or debates. All numbers refer to test queries. \dg Our reconstruction or selection.}
\label{tab:pools}
\end{table*}

\subsection{Pools}

\paragraph{Parallel pools.} Table~\ref{tab:pools} lists the pools. In Belebele \citep{bandarkar2024belebele} the candidates are passages, and every passage exists in all ten languages. In XQuAD-R \citep{artetxe2020xquad,roy2020lareqa} the candidates are sentences, and every answer sentence exists in all eleven. MLQA-R\dg\ \citep{lewis2020mlqa,roy2020lareqa} is only partly parallel: an answer exists in two to four of seven languages.

\paragraph{Natural pools.} In Multi-EuP\dg\ \citep{yang2023multieup} the documents are European Parliament speeches in 24 languages, and debate titles are the queries. Multi-EuP-23\dg\ holds the speeches of 2023 and 2024 from the second release of that dataset. It has almost no documents in common with the first pool but the same source, so it is a replication on fresh documents rather than a new domain. NeuCLIR\dg\ is that new domain: Chinese, Persian and Russian news with human relevance judgments from the TREC NeuCLIR tracks \citep{lawrie2024neuclir,lawrie2025neuclir,lawrie2025neuclirbench}. We use the 105 topics judged in all three languages, with queries in these languages and in English, and sample 25,000 documents per language, keeping all relevant ones. It is natural but not sparse: a topic has relevant documents in 2.8 of the three languages on average.

\paragraph{A constructed case.} MIRACL-Mix combines 25,000 passages from each of six MIRACL languages \citep{zhang2023miracl}. MIRACL judges a query only against passages in its own language, so equal shares must hurt there. We report this pool as a boundary case and do not count it as evidence about natural search.

A dagger marks a pool that we reconstructed or sampled, so scores on it are not comparable with published ones. Appendix~\ref{app:pools} gives the details.

\subsection{Partition-Merge}

Partition-merge avoids comparing scores across languages until the last step. It ranks the documents of each language by cosine, takes the best document of every language, then the second best of every language, and so on. Formally, let $s(q,d)$ be the cosine score, $D_\ell$ the documents in language $\ell$, and $\ell(d)$ the language of $d$. The rank of $d$ within its own language is
\begin{equation}
\rho_q(d) = 1 + \bigl|\{d' \in D_{\ell(d)} : s(q,d') > s(q,d)\}\bigr|.
\end{equation}
The merged list sorts documents by $\rho_q(d)$ and breaks ties by $s(q,d)$. The method needs a language label per document and has no parameters.

Two variants relax the equal shares. \emph{Z-score merge} standardizes the scores of each query within each language and then sorts by them. \emph{Quota merge} gives each language a number of the first 20 slots in proportion to its share of the pool and orders the chosen documents by cosine.

\subsection{Corrections}

\textbf{Mean removal} \citep{libovicky2020neutrality} subtracts a language mean, scaled by $\lambda$, from queries and documents. \textbf{SHIFT} \citep{jang2026shift} subtracts from each document a vector, scaled by $\alpha$, that points from the query language to the document language. \textbf{Steering} \citep{ghorbanpour2026retrieval} moves only the query, along a direction estimated from documents on which the languages disagree. \textbf{LEACE} \citep{belrose2023leace} applies the closed-form affine map that removes linearly available language information. \textbf{CSLS} \citep{lample2018word} lowers the score of documents that are close to many queries:
\begin{equation}
s_{\mathrm{CSLS}}(q,d) = 2\,s(q,d) - \frac{1}{k}\sum_{q' \in N_k(d)} s(q',d),
\end{equation}
where $N_k(d)$ holds the $k$ queries nearest to $d$ among the unlabeled queries of the same split. \textbf{LangSAE} \citep{kim2026langsae} is available to us only for mE5-large, through a third-party reproduction of its autoencoder.

Steering has no public code. Our reimplementation reproduces its published cross-lingual nDCG@20 within 0.8 points for three encoders on two datasets, but two of its settings had to be inferred from the published table. Appendix~\ref{app:reimpl} documents this, the LangSAE check, and where both fall short.

\subsection{Selection, Metrics and Statistics}

\paragraph{Every correction is tuned on every pool.} We split queries 20/80 into development and test by content group, so all versions of a question fall on the same side. Each correction is tuned on the development queries of each encoder and pool, with the grids in Appendix~\ref{app:settings}. The \emph{best correction} is the one with the highest development score, and it is fixed before any test score is computed. Partition-merge is not tuned.

\paragraph{Metrics.} The main metric is nDCG@20 with binary relevance, counting relevant documents equally in every language. Scores are averaged within each query language, then over languages, and multiplied by 100 (``points''). We also report Hits@20, Recall@20, MRR@20, and the \emph{own-language share}, the part of the top 20 that is in the query's language.

\paragraph{Statistics.} Intervals and $p$-values come from a paired bootstrap with 10,000 resamples of content groups, not of queries, because translations of one question are not independent. We apply the Holm correction \citep{holm1979simple} over the seven encoders of each pool, and over the 14 cases in the copy-removal tests. For NeuCLIR\dg\ our plan had asked for intervals only; we print them in Table~\ref{tab:neuclir} and add the correction for uniformity.

\subsection{Removing Relevant Copies}

\paragraph{The intervention.} On Belebele and XQuAD-R we keep $m$ of the $L$ relevant copies of each query and delete the others from that query's candidates. The queries, the encoder and all other documents stay the same, so a change in the ranking of methods can only come from the missing copies. We use $m \in \{1,2,3,5,7,L\}$ and five random orders, with nested sets. In one condition the kept languages are random; in a second, the copy in the query's language is always kept. Corrections keep the settings chosen on the full pool, which if anything works against them.

\paragraph{The number of languages.} With one relevant copy left, we also restrict the candidates to $n \in \{2,3,5,L\}$ languages: that of the query and $n-1$ random others. The copy is either in the query's language or in one of the others.

\paragraph{Predictions.} Let $\Delta(m)$ be the nDCG@20 of partition-merge minus that of cosine with $m$ copies kept. Before the runs we fixed four predictions for the 14 cases, that is, pairs of encoder and pool, with the number of cases each needed. (1)~Fewer copies lower the gain, $\Delta(1) < \Delta(L)$ (12 cases). (2)~One random copy puts the merge below cosine, $\Delta(1) < 0$ (10). (3)~Fewer copies also lower the difference to the best correction (12). (4)~With one copy, more languages lower the gain (10). These are planned follow-ups, not blind tests, because the results on the unedited pools were already known.

\paragraph{Encoders.} We use seven encoders with 0.3 to 0.6 billion parameters: mE5-large and mE5-base \citep{wang2024multilingual}, BGE-M3 \citep{chen2024bgem3}, Qwen3-0.6B \citep{zhang2025qwen3}, GTE-base \citep{zhang2024mgte}, Arctic-L \citep{yu2025arctic} and LaBSE \citep{feng2022labse}. Each runs with its documented pooling and prompt.

\section{Merging on Seven Pools}
\label{sec:merging}

\begin{table*}[t]
\centering\small
\setlength{\tabcolsep}{5pt}
\begin{tabular}{@{}lrrrrrrr@{}}
\toprule
 & \multicolumn{3}{c}{Parallel} & \multicolumn{3}{c}{Natural} & Constructed\\
\cmidrule(lr){2-4}\cmidrule(lr){5-7}\cmidrule(l){8-8}
Encoder & Belebele & XQuAD-R & MLQA-R\dg & NeuCLIR\dg & Multi-EuP\dg & Multi-EuP-23\dg & MIRACL-Mix\\
\midrule
\multicolumn{8}{@{}l}{\emph{Merge minus cosine}}\\
mE5-large & $\mathbf{+24.3}$ & $\mathbf{+23.3}$ & $\mathbf{+11.4}$ & $\mathbf{+4.1}$ & $-0.7$ & $-3.1$ & $-13.4$\\
mE5-base & $\mathbf{+23.7}$ & $\mathbf{+23.8}$ & $\mathbf{+7.5}$ & $+1.8$\ns & $+0.0$\ns & $-0.4$\ns & $-14.3$\\
BGE-M3 & $\mathbf{+0.8}$ & $\mathbf{+3.4}$ & $+0.1$\ns & $-0.4$\ns & $-8.3$ & $-11.1$ & $-12.5$\\
Qwen3-0.6B & $\mathbf{+2.1}$ & $\mathbf{+6.7}$ & $\mathbf{+0.1}$ & $+0.4$\ns & $-6.0$ & $-8.1$ & $-15.4$\\
GTE-base & $\mathbf{+0.7}$ & $\mathbf{+3.4}$ & $-0.2$ & $-1.0$\ns & $-8.1$ & $-10.9$ & $-12.4$\\
Arctic-L & $\mathbf{+1.8}$ & $\mathbf{+5.4}$ & $\mathbf{+0.9}$ & $-0.6$\ns & $-9.5$ & $-11.6$ & $-13.6$\\
LaBSE & $\mathbf{+5.1}$ & $\mathbf{+4.0}$ & $\mathbf{+1.2}$ & $-0.6$\ns & $-1.5$ & $-1.9$ & $-6.3$\\
\midrule
\multicolumn{8}{@{}l}{\emph{Merge minus best correction (chosen on development queries)}}\\
mE5-large & $\mathbf{+0.4}$ & $\mathbf{+2.4}$ & $-4.7$ & $-3.9$ & $-14.1$ & $-14.7$ & $-13.1$\\
mE5-base & $\mathbf{+5.6}$ & $\mathbf{+3.0}$ & $-4.5$ & $+0.3$\ns & $-10.6$ & $-11.8$ & $-14.3$\\
BGE-M3 & $-0.5$ & $\mathbf{+2.7}$ & $-3.7$ & $-3.0$ & $-10.4$ & $-12.8$ & $-12.6$\\
Qwen3-0.6B & $\mathbf{+0.6}$ & $\mathbf{+3.7}$ & $-0.9$ & $-1.4$\ns & $-8.6$ & $-11.1$ & $-15.1$\\
GTE-base & $-1.5$ & $\mathbf{+2.6}$ & $-3.1$ & $-0.6$\ns & $-10.7$ & $-13.1$ & $-12.2$\\
Arctic-L & $-0.4$\ns & $\mathbf{+3.9}$ & $-0.2$ & $-2.1$\ns & $-10.7$ & $-13.5$ & $-13.4$\\
LaBSE & $-4.0$ & $-0.7$ & $-4.7$ & $-2.8$ & $-6.3$ & $-7.4$ & $-13.3$\\
\bottomrule
\end{tabular}
\caption{Partition-merge gains over cosine on the fully parallel pools, changes little on NeuCLIR, where most languages hold an answer, and loses where few do. Differences in nDCG@20 points on test queries. Bold: merge is significantly better. \textsuperscript{ns}: not significant ($p \geq .05$, paired bootstrap over content groups, Holm-corrected over the seven encoders of a column). All corrections are tuned per encoder and pool. \dg Our reconstruction or selection. Scores of every method are in Appendix~\ref{app:scores}.}
\label{tab:merge}
\end{table*}

\begin{table*}[t]
\centering\small
\setlength{\tabcolsep}{4.5pt}
\begin{tabular}{@{}lrrrrrrrrrrrr@{}}
\toprule
 & \multicolumn{3}{c}{Own-language share} & \multicolumn{3}{c}{Hits@20} & \multicolumn{3}{c}{Recall@20} & \multicolumn{3}{c}{MRR@20}\\
\cmidrule(lr){2-4}\cmidrule(lr){5-7}\cmidrule(lr){8-10}\cmidrule(l){11-13}
Pool & Cos & Merge & Best & Cos & Merge & Best & Cos & Merge & Best & Cos & Merge & Best\\
\midrule
Belebele & 30.3 & 10.0 & 16.8 & 95.7 & 94.5 & 95.9 & 74.9 & 84.2 & 84.1 & 87.5 & 86.8 & 88.3\\
XQuAD-R & 30.8 & 9.9 & 18.0 & 96.0 & 95.2 & 96.0 & 65.7 & 76.1 & 73.8 & 79.8 & 78.9 & 80.2\\
MLQA-R\dg & 46.1 & 14.9 & 31.3 & 77.2 & 74.4 & 79.0 & 48.1 & 51.5 & 56.2 & 55.5 & 54.2 & 57.4\\
NeuCLIR\dg & 56.6 & 26.1 & 47.0 & 93.1 & 96.2 & 94.9 & 19.9 & 21.7 & 21.6 & 67.2 & 68.4 & 68.7\\
Multi-EuP\dg & 21.3 & 4.7 & 10.1 & 79.9 & 79.6 & 83.4 & 20.7 & 15.2 & 24.6 & 59.1 & 59.8 & 64.9\\
Multi-EuP-23\dg & 22.6 & 4.7 & 9.5 & 80.8 & 78.7 & 83.9 & 29.9 & 20.7 & 34.5 & 62.5 & 62.9 & 67.2\\
MIRACL-Mix & 75.7 & 19.8 & 75.8 & 91.4 & 85.4 & 92.5 & 88.4 & 76.4 & 89.5 & 72.6 & 66.3 & 73.5\\
\bottomrule
\end{tabular}
\caption{On Belebele and XQuAD-R, partition-merge raises recall but not Hits@20 or MRR@20: it finds more copies of an answer, not more answers. All values are averages over the seven encoders (\%). Own-language share is the part of the top 20 that is in the query's language. Best: the correction chosen on development queries by nDCG@20.}
\label{tab:metrics}
\end{table*}

\begin{figure*}[t]
\centering
\includegraphics[width=\textwidth]{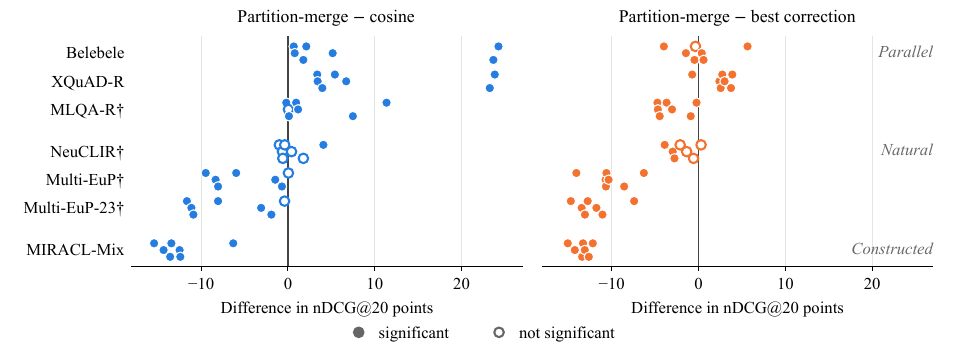}
\caption{Partition-merge on all seven pools. Each dot is one encoder; the values are those of Table~\ref{tab:merge}. Right of zero, partition-merge is better. Filled dots are significant after Holm correction over the seven encoders of a pool ($p < .05$). Dots are spread vertically for legibility only. \dg Our reconstruction or selection.}
\label{fig:pools}
\end{figure*}

\paragraph{On fully parallel pools, partition-merge is a strong baseline.} On Belebele and XQuAD-R it improves on cosine for all seven encoders, by 0.7 to 24.3 points (Table~\ref{tab:merge}, top; Figure~\ref{fig:pools}, left). The gain is largest for the two mE5 models, whose cosine rankings favor the query's language most. Against the best correction, tuned on development queries, partition-merge is significantly ahead in nine of 14 cases and significantly behind in four (bottom; Figure~\ref{fig:pools}, right). It has no parameters and never sees a development query.

\paragraph{The gain comes from finding more copies.} On these two pools partition-merge raises Recall@20 by about ten points on average, but lowers Hits@20 and MRR@20 by about one (Table~\ref{tab:metrics}). It finds the remaining translations of an answer that cosine had already found. A user who needs one good answer would not notice a benefit.

\paragraph{On the partly parallel pool, it falls behind.} On MLQA-R\dg, where 3.7 of seven languages hold an answer, partition-merge still beats cosine significantly for five of seven encoders, for one of them by only 0.1 points, and is significantly below it for GTE-base. It loses to the best correction for all seven, by 0.2 to 4.7 points.

\paragraph{On parliamentary speeches, it loses to every best correction.} On both Multi-EuP pools partition-merge trails the best correction for all seven encoders, by 6.3 to 14.7 points. It is also below plain cosine for six of seven, and level with it for mE5-base. Against cosine the loss is in recall; Hits@20 and MRR@20 change little (Table~\ref{tab:metrics}). For Multi-EuP-23\dg\ we had predicted a loss of more than one point to the best correction for at least five encoders; it holds for seven. The two pools share a source, so the second shows that the result holds on new documents, not in a new domain.

\paragraph{A natural pool is not enough to make merging fail.} On NeuCLIR\dg\ partition-merge stays within about one point of cosine for five encoders and is significantly better for mE5-large ($+4.1$). We had written down before scoring that the loss should be smaller here than on Multi-EuP\dg, because most topics have relevant documents in all three languages. This held for all seven encoders. Partition-merge still trails the best correction for six encoders, significantly for three. With 84 test topics the intervals are about two points wide on each side, so small differences cannot be resolved. On judged documents only, the losses to the best correction are smaller and none is significant. For mE5-large the difference goes from $-3.9$ to $-0.1$ (Table~\ref{tab:neuclir}), so part of the loss may come from unjudged documents.

\paragraph{On MIRACL-Mix, it must lose, and it does.} Only the query's own language holds answers there, and partition-merge loses 6.3 to 15.4 points to cosine. The corrections do not help either: the best one improves significantly on cosine for LaBSE only.

\paragraph{Softer merges trade one risk for the other.} Compared with partition-merge, z-score merge is worse for every encoder on Belebele and XQuAD-R, by 0.2 to 3.4 points, and better for every encoder on the natural pools, by 0.3 to 12.2 (Appendix~\ref{app:scores}). It is above or level with cosine for six encoders on Multi-EuP\dg\ and above it for four on Multi-EuP-23\dg, but below the best correction for all seven on both. The large losses therefore belong to strictly equal shares, not to every merge of per-language lists.

\paragraph{No correction wins everywhere.} Mean removal and CSLS are chosen most often, each for at least one encoder on every pool, while the choice for a given encoder changes from pool to pool. CSLS depends strongly on its neighborhood size. At the published $k=10$ it is below cosine on XQuAD-R for six encoders; development data choose 200 or more on that pool (Appendix~\ref{app:settings}).

\section{Removing Copies}
\label{sec:removing}

The pools of Table~\ref{tab:merge} differ in domain, size and query type, so the comparison across them cannot name a cause. Here only the relevant copies change.

\begin{table}[t]
\centering\footnotesize
\setlength{\tabcolsep}{4pt}
\begin{tabular}{@{}p{0.68\columnwidth}cc@{}}
\toprule
Statement & Needed & Held\\
\midrule
Fewer copies lower the gain over cosine & 12 & 14/14\\
One random copy: merge below cosine & 10 & 2/14\\
Fewer copies lower merge against the best correction & 12 & 14/14\\
One copy: more languages lower the gain & 10 & 14/14\\
\emph{No prediction:} one copy, query's language: merge below cosine & -- & 13/14\\
\bottomrule
\end{tabular}
\caption{Outcome of the copy-removal tests over 14 pairs of encoder and pool. ``Needed'' is the number of pairs fixed before the runs; the dash marks a planned comparison without a prediction. Three predictions held; the second failed. A pair counts if the difference is significant after Holm correction over the 14 pairs (fourth row: if the estimate has the predicted sign).}
\label{tab:outcome}
\end{table}

\subsection{Number and Place of the Copies}

\begin{figure*}[t]
\centering
\includegraphics[width=\textwidth]{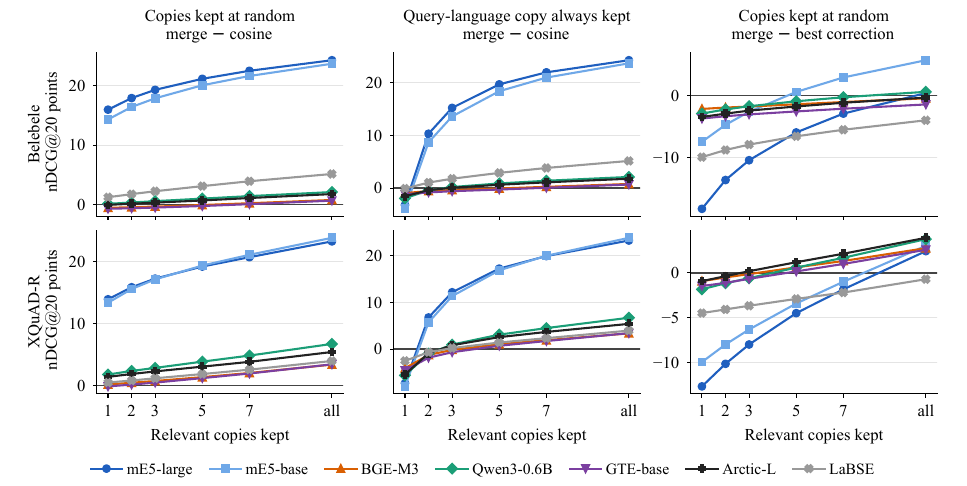}
\caption{Removing translated copies takes away the advantage of partition-merge. Each point is the difference in nDCG@20 on the same queries and distractors when $m$ relevant copies are kept. Left: random copies, against cosine. Middle: the copy in the query's language is always kept, against cosine. Right: random copies, against the correction chosen on the full pool. Above zero, partition-merge is better. With all copies, partition-merge is significantly ahead of the best correction in nine of the 14 cases; with one, in none.}
\label{fig:removal}
\end{figure*}

\paragraph{Without copies, the advantage over corrections is gone.} With all copies present, partition-merge is significantly ahead of the best correction in nine of 14 cases. With one random copy left it is significantly behind in all 14, by 0.9 to 18.2 points (Figure~\ref{fig:removal}, right). Nothing else in the pool has changed. A comparison between equal shares and corrections on translated data is therefore, to a large extent, a comparison of how well they collect copies.

\paragraph{The gain over cosine shrinks, but often survives.} Fewer copies lower the gain over cosine in all 14 cases (Table~\ref{tab:outcome}). We had also predicted that partition-merge would fall below cosine once a single random copy is left. This prediction failed: it holds in two cases, and in eight partition-merge is still significantly better. For mE5-large on Belebele the gain drops from 24.3 to 15.9 points, not below zero.

\paragraph{The place of the copy matters.} A random copy is usually not in the query's language, and there a biased cosine ranking does badly. If the one remaining copy is in the query's language, partition-merge falls significantly below cosine in 13 of 14 cases (Figure~\ref{fig:removal}, middle). For mE5-large on XQuAD-R the difference is then $-7.3$ points, against $+16.0$ when the copy is in another language. We had planned this comparison but made no prediction about it. In these two pools, then, the gain over cosine comes from queries whose remaining copy is in another language.

\paragraph{This does not carry over to natural pools as a rule.} NeuCLIR\dg\ has no English documents, yet partition-merge is below cosine on its English queries for all seven encoders, by 1.3 to 4.0 points (Table~\ref{tab:neuclir}). On Multi-EuP\dg\ 62\% of the queries have no answer in their own language, and partition-merge loses to cosine about as much on them as on the others (for BGE-M3, $-7.9$ and $-7.6$ points). We made this last split after the runs.

\begin{figure}[t]
\centering
\includegraphics[width=\columnwidth]{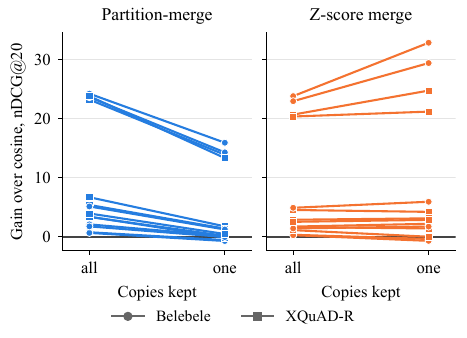}
\caption{With one random copy left, the gain of partition-merge over cosine shrinks for all 14 pairs of encoder and pool, while that of z-score merge grows for nine. Each line is one pair; nDCG@20 points on test queries.}
\label{fig:zscore}
\end{figure}

\paragraph{These results hold for equal shares, not for every merge.} With one random copy, z-score merge is above cosine in 12 of 14 cases, and in nine its gain is larger than with all copies (Figure~\ref{fig:zscore}). It is below the best correction in ten cases, by 0.8 to 5.2 points, and above it in four. A merge that lets scores decide how many slots a language gets depends much less on the copies.

\subsection{Number of Languages}
\label{sec:numlang}

\begin{figure*}[t]
\centering
\includegraphics[width=\textwidth]{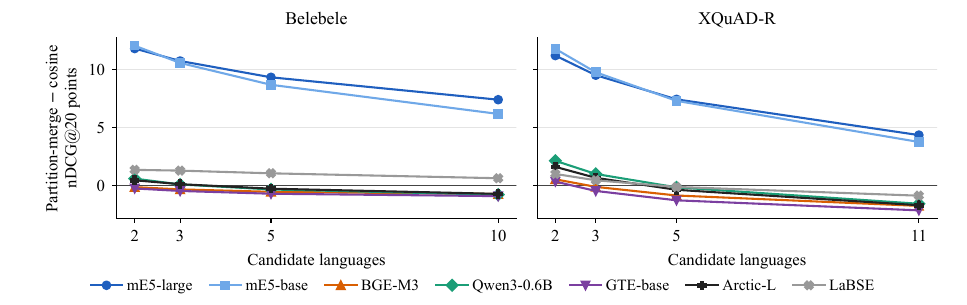}
\caption{With one relevant copy, more candidate languages lower the difference between partition-merge and cosine in all 14 cases. Each point is the mean of two conditions, the copy in the query's language and the copy in another language. Above zero, partition-merge is better.}
\label{fig:numlang}
\end{figure*}

\paragraph{More languages make equal shares more costly.} With one relevant copy, going from two candidate languages to all ten or eleven lowers the difference between partition-merge and cosine in all 14 cases, as predicted (Figure~\ref{fig:numlang}). A likely reason is that with two languages an equal share still leaves half of the ranking to the language that holds the answer, and with ten it leaves a tenth.

\paragraph{This is compatible with an earlier result.} \citet{amiraz2025crosslingual} found that equal shares raise Hits@20 for BGE-M3 and mE5-large on an Arabic-English pool without translated copies. Our setting with two languages and one copy resembles theirs. Weighting queries whose copy is in their own language and queries whose copy is in the other language equally, partition-merge raises Hits@20 there for all seven encoders on both pools, by 0.1 to 17.6 points. With all languages it does so in five of 14 cases. The second count depends on the weighting: if the copy falls in a random language, it is nine of 14, and mE5-large gains under either weighting. Fewer languages also mean fewer candidates, which we did not control. The number of languages can therefore explain part of the difference at most. We made this comparison after the runs.

\section{Discussion}
\label{sec:discussion}

\paragraph{What to report.} Three habits follow from the results, and none needs new data. \emph{(i)} Include partition-merge. It has no parameters, and a correction that does not beat it on a parallel pool may gain only from evening out languages. \emph{(ii)} State how many languages hold an answer, and how often the query's language is one of them. Without them a reader cannot tell how much an equal share is favored by construction. \emph{(iii)} On a parallel pool, repeat the evaluation with one relevant copy per query, and separate the case in which that copy is in the query's language. This costs only a second scoring pass, and it reversed the ranking of methods in nine of our 14 cases.

\paragraph{What we do not claim.} Parallel pools are not a poor test of language bias, and we do not show that they rank corrections wrongly among themselves. Nor does partition-merge fail on natural data as such: NeuCLIR\dg\ is natural, and merging does little harm there. What does not carry over is a margin measured where every language holds a copy.

\paragraph{How far the explanation reaches.} The copy-removal test shows a cause within two translated pools. That the same cause is at work on Multi-EuP is an inference, and a weak one. In its favor, partition-merge does little harm on NeuCLIR\dg, as we had predicted. Against it, partition-merge loses on Multi-EuP\dg\ whether or not the query's language holds an answer. Another cause is likely there: with 24 languages, equal shares place at most one document per language in the top 20 and leave out at least four languages. The languages also differ widely in their number of speeches, but quota merge, which respects these numbers, still trails the best correction for all seven encoders.

\section{Conclusion}

How good an equal-share merge looks on a translated collection depends on how many languages hold a copy of the answer. A merge with no parameters is ahead of the best tuned correction in most cases when every language holds a copy, and behind it in every case when one copy is left in the same pool. In the single-copy test it gains over plain cosine only when the answer lies outside the query's language. Reporting this baseline, the spread of answers over languages, and a single-copy score would make results on translated collections easier to interpret. Why equal shares lose on parliamentary speeches is only partly explained by this test.

\section*{Limitations}

The copy-removal test covers two translated datasets of short passages and sentences, and its conclusions may not hold for long documents. The two Multi-EuP pools share one source, so our evidence for natural collections with few relevant languages comes from one domain. NeuCLIR adds a second domain, but with 84 test topics, three document languages and weaker labels for Persian. We rebuilt or sampled five of the seven pools, and their scores should not be compared with published ones.

All seven encoders are dense models with fewer than one billion parameters; we tested no larger models, sparse models or rerankers. Steering is our reimplementation, with two settings inferred from the published results. LangSAE is available to us for one encoder only, through a third-party reproduction. A stronger correction could change where partition-merge stands on parallel pools.

The study was not blind. The first comparison on five of the pools was complete before we planned the copy-removal test, and we corrected the instruction of one encoder after seeing its effect (Appendix~\ref{app:qwen}). An earlier rule for calling partition-merge competitive on parallel pools had failed (Appendix~\ref{app:rule}). We list all rules, outcomes and changes in the protocol that will be released with the code.

\section*{Ethical considerations}

Methods that even out languages move documents down as well as up. In a collection where one language holds the answers, equal shares push correct documents below incorrect ones, and speakers of that language bear the cost. We therefore advise against using any of these methods, including the merge, without checking where relevant documents lie. Multi-EuP contains public speeches by named politicians, and NeuCLIR contains news articles under their publishers' copyright. We will release identifiers, splits and code, not texts, and we analyze no individual speaker. All pools come from existing public datasets under the licenses listed in Appendix~\ref{app:repro}; no new human data were collected.

\section*{Use of AI assistants}

The authors used AI assistants (Claude, Anthropic) to write and run experiment code, including the second implementation used to recompute results, to search the literature, and to draft and edit text in all sections. The authors take responsibility for the content of this paper.

\bibliography{refs}
\appendix
\section{Pools}
\label{app:pools}

\begin{table*}[t]
\centering\footnotesize
\setlength{\tabcolsep}{2pt}
\begin{tabular}{@{}lrrrrrrrrrrr@{}}
\toprule
 & \multicolumn{2}{c}{All queries, merge $-$} & \multicolumn{4}{c}{Merge $-$ cosine, by query language} & \multicolumn{3}{c}{Judged@20 (\%)} & \multicolumn{2}{c}{Judged only, $-$}\\
\cmidrule(lr){2-3}\cmidrule(lr){4-7}\cmidrule(lr){8-10}\cmidrule(l){11-12}
Encoder & cosine & best & English & Chinese & Persian & Russian & Cos & Merge & Best & cosine & best\\
\midrule
mE5-large & $+4.1$\ci{2.2, 6.0} & $-3.9$\ci{-6.4, -1.5} & $-2.2$ & $+3.1$ & $+9.2$ & $+6.3$ & 87 & 83 & 97 & $+5.5$ & $-0.1$\\
mE5-base & $+1.8$\ci{-0.1, 3.7} & $+0.3$\ci{-1.4, 1.9} & $-3.8$ & $+2.8$ & $+4.9$ & $+3.1$ & 89 & 82 & 84 & $+3.6$ & $+0.5$\\
BGE-M3 & $-0.4$\ci{-2.0, 1.2} & $-3.0$\ci{-4.9, -1.0} & $-1.7$ & $+0.6$ & $-0.8$ & $+0.5$ & 96 & 93 & 98 & $-0.0$ & $-2.1$\\
Qwen3-0.6B & $+0.4$\ci{-1.4, 2.1} & $-1.4$\ci{-3.2, 0.4} & $-2.6$ & $-0.3$ & $+2.4$ & $+2.2$ & 97 & 95 & 98 & $+0.6$ & $-1.2$\\
GTE-base & $-1.0$\ci{-2.4, 0.3} & $-0.6$\ci{-2.2, 1.0} & $-2.1$ & $+1.8$ & $-2.5$ & $-1.1$ & 97 & 96 & 98 & $-0.9$ & $-0.3$\\
Arctic-L & $-0.6$\ci{-2.7, 1.5} & $-2.1$\ci{-4.3, 0.1} & $-4.0$ & $+0.8$ & $-1.1$ & $+1.9$ & 98 & 97 & 97 & $-0.4$ & $-2.0$\\
LaBSE & $-0.6$\ci{-2.6, 1.2} & $-2.8$\ci{-4.7, -0.9} & $-1.3$ & $-1.2$ & $-1.1$ & $+1.1$ & 84 & 83 & 87 & $-0.5$ & $-1.9$\\
\bottomrule
\end{tabular}
\caption{Checks on NeuCLIR\dg\ (nDCG@20 points; brackets: 95\% intervals over topics). English queries have no document in their own language. Judged@20 is the share of the top 20 that assessors judged for the topic. The last two columns repeat the first two after removing all documents without a judgment for the topic.}
\label{tab:neuclir}
\end{table*}
\begin{table*}[t]
\centering\small
\setlength{\tabcolsep}{5pt}
\begin{tabular}{@{}lrrrrrrrr@{}}
\toprule
 & \multicolumn{8}{c}{Neighborhood size $k$}\\
\cmidrule(l){2-9}
Pool & 5 & 10 & 20 & 50 & 100 & 200 & 500 & 1000\\
\midrule
Belebele & $-2.6$ & $-1.1$ & $+0.7$ & $+2.3$ & $+2.7$ & $+2.8$ & $+2.8$ & $+2.7$\\
XQuAD-R & $-5.2$ & $-3.7$ & $-2.2$ & $-0.5$ & $+0.3$ & $+0.7$ & $+1.0$ & $+1.0$\\
MLQA-R\dg & $-0.4$ & $+1.1$ & $+1.9$ & $+2.3$ & $+2.4$ & $+2.4$ & $+2.3$ & $+2.2$\\
NeuCLIR\dg & $-3.4$ & $-1.1$ & $-0.0$ & $+0.6$ & $+0.8$ & $+1.0$ & $+1.0$ & $+1.0$\\
Multi-EuP\dg & $+0.1$ & $+0.6$ & $+1.1$ & $+2.1$ & $+2.5$ & $+2.7$ & $+2.6$ & $+2.4$\\
Multi-EuP-23\dg & $-0.3$ & $+0.2$ & $+0.8$ & $+2.0$ & $+2.4$ & $+2.5$ & $+2.4$ & $+2.2$\\
MIRACL-Mix & $+0.3$ & $+0.4$ & $+0.6$ & $+0.5$ & $+0.4$ & $+0.4$ & $+0.4$ & $+0.2$\\
\bottomrule
\end{tabular}
\caption{CSLS minus cosine on test queries by neighborhood size, averaged over seven encoders (nDCG@20 points).}
\label{tab:csls}
\end{table*}
\paragraph{MLQA-R\dg.} We found no public release of MLQA-R, so we split the MLQA test contexts into sentences with a fixed segmenter and label the sentence that contains the answer.

\paragraph{Multi-EuP\dg.} The official development and test topics are not distributed, so we use all 27,212 released documents with our own split. A bootstrap group is a set of queries linked by shared relevant documents. In 19\% of the 842 groups the language versions of a query do not share the same relevant set. Leaving these groups out does not change any conclusion.

\paragraph{Multi-EuP-23\dg.} We take the 2023 and 2024 speeches of the second release and apply the same builder and split rule. Two documents and 602 query titles also occur in the first pool. The share of inconsistent groups is 12\%.

\paragraph{NeuCLIR\dg.} We use the 105 topics of the 2023 and 2024 multilingual tasks. A document is relevant if it was judged ``somewhat valuable'' or ``very valuable'', which is the binary rule of the track. Queries join title and description, in human translations. The pool holds all relevant documents and a uniform sample of the other documents judged for these topics or drawn at random, up to 25,000 per language. The pool size was reduced from 50,000 per language for encoding time, before any score was computed. Four properties limit this pool. It has 84 test topics and 21 development topics. Its documents are mostly ones that a TREC system retrieved, so it is harder than a sample of news. Assessor agreement on binary labels is lower for Persian (Cohen's $\kappa = 0.15$ in the 2022 re-assessment, against 0.56 for Chinese and 0.54 for Russian; \citealp{lawrie2023overview}). Encoders see only the first 512 tokens of documents that were judged in full. Table~\ref{tab:neuclir} reports the checks we planned for this pool.

\section{Settings}
\label{app:settings}

\paragraph{Grids.} Mean removal tries $\lambda$ from 0.25 to 1.5 in steps of 0.25. SHIFT tries $\alpha \in \{0.2, 0.4, 0.6, 0.8, 1, 1.2, 1.5\}$, steering $\alpha \in \{0.05, 0.1, 0.15, 0.2, 0.25, 0.3, 0.4, 0.5\}$, and CSLS $k \in \{5, 10, 20, 50, 100, 200, 500, 1000\}$. LEACE and LangSAE have no setting.

\paragraph{Published against tuned settings.} Table~\ref{tab:published} shows what tuning changes. Development tuning matters most for CSLS, whose published neighborhood size, $k=10$, comes from word translation.

\paragraph{CSLS neighborhoods.} An earlier version of this study stopped at $k=50$, the largest value allowed, and chose it almost everywhere. We therefore extended the grid. Table~\ref{tab:csls} shows the test scores over the whole range. A neighborhood is drawn from the queries of a split, and the development split is a quarter of the size of the test split, so the chosen $k$ need not be the best one for test queries. The larger grid changes which method is the best correction in 11 of the 49 pairs of encoder and pool. With the old limit, partition-merge would be significantly ahead of the best correction in ten of the 14 cases on Belebele and XQuAD-R, not nine. On Belebele most encoders choose $k=1000$, the new limit, but the scores are flat there.

\paragraph{Language statistics.} No statistic uses evaluation data. They come from TED2020 \citep{reimers2020making} for Belebele, whose passages are drawn from FLORES, and from the FLORES-200 development set \citep{nllb2024scaling} for the other pools. We draw 500 aligned sentences five times and average each query's score over the five fits. SHIFT uses its authors' released vectors where they exist, and we estimate the missing ones with the published formula.

\section{Baselines We Reimplemented}
\label{app:reimpl}

\begin{table}[t]
\centering\footnotesize
\setlength{\tabcolsep}{4pt}
\begin{tabular}{@{}llrrrr@{}}
\toprule
 & & \multicolumn{2}{c}{nDCG@20} & \multicolumn{2}{c}{Own share}\\
\cmidrule(lr){3-4}\cmidrule(l){5-6}
Encoder & Data & Ours & Paper & Ours & Paper\\
\midrule
mE5-large & XQuAD & 71.2 & 72.0 & 16.5 & 14.5\\
mE5-large & Belebele & 65.0 & 64.5 & 10.4 & 22.9\\
BGE-M3 & XQuAD & 70.1 & 70.0 & 13.6 & 12.1\\
BGE-M3 & Belebele & 74.5 & 74.1 & 7.8 & 9.4\\
mE5-base & XQuAD & 62.4 & 63.1 & 12.4 & 18.6\\
mE5-base & Belebele & 55.7 & 56.1 & 8.6 & 27.3\\
\bottomrule
\end{tabular}
\caption{Our steering against the published scores of \citet{ghorbanpour2026retrieval}, on their pools. Only copies in other languages count as relevant here. nDCG agrees within 0.8 points; the own-language share (\%) does not for mE5 on Belebele.}
\label{tab:steering}
\end{table}
\paragraph{Steering.} No official code is available. Table~\ref{tab:steering} compares our version with the published table. We chose the implementation by its agreement with that table, after about 85 settings, and never by comparing it with partition-merge. The two mE5-base rows were held out from this choice. The fusion depth (100) and the strength ($\alpha = 0.3$) are inferred, because the paper does not state them. Our version removes more own-language results on Belebele than reported, and we do not know why. For Qwen3-0.6B on Belebele, with our old instruction (Appendix~\ref{app:qwen}), we reach 70.0 against 68.8 published. The published BGE-M3 scores match mean pooling. The table uses mean pooling for this check only; everywhere else we use the model's official CLS pooling.

\paragraph{LangSAE.} The authors released no weights. We use a public third-party reproduction for mE5-large trained at the published scale.\footnote{Hugging Face, \texttt{Chaeseung/\allowbreak LangSAE-multilingual-e5-large-repro}, revision \texttt{347ce0f1}.} On the XQuAD setting of the LangSAE paper it reaches 86.9 nDCG@20, against 86.1 published. It was trained on ten languages. These are exactly the languages of our Belebele pool; every other pool has at least one language outside them. Its training text includes MIRACL, so we do not let it be the best correction on MIRACL-Mix. No weights exist for the other six encoders, and at the speed we measured, embedding the training text alone would take us more than five days per encoder.

\section{The Qwen3 Instruction}
\label{app:qwen}

In an earlier version of this study, Qwen3-0.6B was run with a query instruction that we had written ourselves, and its cosine scores were unusually low. A check showed that the wording was the cause. It moved the queries close together, and on XQuAD-R 1\% of the documents then filled 62\% of the top-20 positions. With the instruction shipped with the model that share is 6\%, and nDCG@20 rises from 28.6 to 65.5. On the full Yoruba MIRACL collection our pipeline reaches 73.9 nDCG@10, against a published 72.1. All results reported here use the shipped instruction, which we adopted after seeing this difference and did not tune. The large gains from CSLS and LEACE that we saw for this encoder before reflected our instruction rather than language bias. Before this change and the final rerun, the third prediction of Section~3.5 held in 13 of 14 cases, now 14, and partition-merge was significantly ahead of the best correction in seven of 14 cases with all copies, now nine. The other prediction counts did not change.

\section{An Earlier Decision Rule}
\label{app:rule}

Before the first runs we fixed a rule for calling partition-merge competitive on parallel pools: a difference to the best correction of at least $-1.0$ points on two of the three pools, for four of five encoders (mE5-large, BGE-M3, Qwen3-0.6B, GTE-base and Arctic-L). It held for three of five, so the rule failed. With the corrected instruction, Qwen3-0.6B also meets it, which would make four of five. We do not withdraw the original failure, because we made the correction after we knew the result. The main text does not use this rule.

The first version also ran a rule for choosing a correction from label-free signals, on 19 encoder-pool pairs. It came within one point of the best of five methods in 58\% of them, where we had required 80\%. That test used the old Qwen3 instruction and we did not repeat it.

\section{All Scores}
\label{app:scores}

\begin{table*}[p]
\centering\footnotesize
\setlength{\tabcolsep}{5pt}
\begin{tabular}{@{}lrrrrrrr@{}}
\toprule
Method & mE5-large & mE5-base & BGE-M3 & Qwen3-0.6B & GTE-base & Arctic-L & LaBSE\\
\midrule
\emph{Belebele}\\
Cosine & 64.1 & 58.5 & 85.9 & 84.1 & 84.2 & 83.7 & 59.6\\
\addlinespace[1pt]
Partition-merge & 88.4 & 82.2 & 86.7 & 86.2 & 84.8 & 85.5 & 64.8\\
Z-score merge & 87.9 & 81.5 & 86.3 & 85.9 & 84.4 & 85.1 & 64.5\\
Quota merge & 84.3 & 78.2 & 86.4 & 85.5 & 84.6 & 84.9 & 63.7\\
\addlinespace[1pt]
Mean removal & 83.0 & 76.5 & 86.3 & 85.9 & 86.0 & 85.8 & 67.9\\
SHIFT & 88.0 & 75.2 & 86.1 & 85.6 & 84.2 & 84.7 & 63.0\\
Steering & 80.1 & 73.4 & 86.0 & 84.7 & 84.2 & 83.9 & 62.8\\
LEACE & 81.5 & 75.2 & 85.9 & 85.7 & 84.1 & 84.5 & 64.8\\
CSLS & 66.2 & 60.4 & 87.2 & 84.9 & 86.3 & 85.7 & 68.8\\
LangSAE & 81.0 & -- & -- & -- & -- & -- & --\\
Best correction & {\scriptsize SHIFT 1.2} & {\scriptsize MeanRem 0.5} & {\scriptsize CSLS 1000} & {\scriptsize LEACE} & {\scriptsize CSLS 1000} & {\scriptsize MeanRem 0.75} & {\scriptsize CSLS 500}\\
\midrule
\emph{XQuAD-R}\\
Cosine & 56.8 & 49.9 & 75.0 & 65.5 & 66.8 & 72.2 & 57.8\\
\addlinespace[1pt]
Partition-merge & 80.1 & 73.7 & 78.4 & 72.2 & 70.2 & 77.6 & 61.7\\
Z-score merge & 77.5 & 70.3 & 76.7 & 70.1 & 67.9 & 75.1 & 60.3\\
Quota merge & 76.4 & 70.1 & 77.0 & 70.4 & 68.9 & 75.8 & 60.7\\
\addlinespace[1pt]
Mean removal & 77.7 & 70.7 & 75.5 & 68.5 & 67.7 & 73.9 & 61.0\\
SHIFT & 76.6 & 69.3 & 75.2 & 68.0 & 66.8 & 73.5 & 61.0\\
Steering & 70.1 & 62.2 & 75.4 & 67.2 & 67.1 & 73.4 & 59.4\\
LEACE & 76.7 & 69.2 & 75.7 & 68.5 & 66.3 & 73.7 & 61.8\\
CSLS & 57.5 & 50.5 & 75.6 & 65.9 & 67.6 & 72.0 & 62.5\\
LangSAE & 64.2 & -- & -- & -- & -- & -- & --\\
Best correction & {\scriptsize MeanRem 0.75} & {\scriptsize MeanRem 0.75} & {\scriptsize CSLS 500} & {\scriptsize LEACE} & {\scriptsize CSLS 500} & {\scriptsize LEACE} & {\scriptsize CSLS 200}\\
\midrule
\emph{MLQA-R\dg}\\
Cosine & 38.9 & 36.5 & 49.6 & 49.3 & 43.2 & 51.3 & 27.8\\
\addlinespace[1pt]
Partition-merge & 50.2 & 44.0 & 49.6 & 49.4 & 43.0 & 52.2 & 28.9\\
Z-score merge & 46.7 & 40.8 & 49.7 & 49.2 & 43.0 & 52.1 & 29.9\\
Quota merge & 47.9 & 42.7 & 49.4 & 49.1 & 42.9 & 51.6 & 28.8\\
\addlinespace[1pt]
Mean removal & 54.9 & 48.4 & 50.7 & 49.8 & 45.4 & 52.4 & 30.4\\
SHIFT & 53.1 & 47.5 & 49.6 & 49.4 & 43.3 & 52.1 & 30.9\\
Steering & 47.3 & 42.4 & 49.7 & 49.5 & 43.4 & 51.7 & 28.3\\
LEACE & 52.8 & 47.3 & 50.1 & 49.7 & 43.3 & 52.0 & 30.1\\
CSLS & 40.4 & 37.5 & 53.3 & 50.3 & 46.1 & 52.3 & 33.7\\
LangSAE & 44.1 & -- & -- & -- & -- & -- & --\\
Best correction & {\scriptsize MeanRem 0.75} & {\scriptsize MeanRem 0.75} & {\scriptsize CSLS 100} & {\scriptsize CSLS 200} & {\scriptsize CSLS 200} & {\scriptsize MeanRem 0.75} & {\scriptsize CSLS 50}\\
\midrule
\emph{NeuCLIR\dg}\\
Cosine & 40.2 & 38.1 & 42.7 & 46.6 & 47.9 & 51.6 & 28.0\\
\addlinespace[1pt]
Partition-merge & 44.3 & 39.9 & 42.3 & 47.0 & 46.9 & 51.0 & 27.4\\
Z-score merge & 46.1 & 42.7 & 43.3 & 48.5 & 47.2 & 51.9 & 28.2\\
Quota merge & 44.5 & 40.4 & 42.6 & 47.1 & 47.2 & 51.2 & 27.9\\
\addlinespace[1pt]
Mean removal & 48.2 & 43.1 & 43.4 & 48.2 & 47.3 & 53.2 & 28.8\\
SHIFT & 47.9 & 42.3 & 42.9 & 48.1 & 47.6 & 52.5 & 28.8\\
Steering & 43.6 & 39.6 & 42.3 & 49.6 & 47.9 & 53.1 & 28.1\\
LEACE & 47.6 & 42.2 & 43.4 & 48.4 & 48.4 & 52.4 & 30.2\\
CSLS & 42.4 & 38.2 & 45.3 & 46.1 & 47.4 & 51.2 & 29.7\\
LangSAE & 39.1 & -- & -- & -- & -- & -- & --\\
Best correction & {\scriptsize MeanRem 1.0} & {\scriptsize Steer 0.25} & {\scriptsize CSLS 100} & {\scriptsize LEACE} & {\scriptsize CSLS 50} & {\scriptsize Steer 0.3} & {\scriptsize LEACE}\\
\bottomrule
\end{tabular}
\caption{nDCG@20 of every method, each correction at the setting chosen on development queries. The last line of each block names the best correction and its setting. LangSAE is a third-party reproduction for mE5-large.}
\label{tab:scores1}
\end{table*}
\begin{table*}[p]
\centering\footnotesize
\setlength{\tabcolsep}{5pt}
\begin{tabular}{@{}lrrrrrrr@{}}
\toprule
Method & mE5-large & mE5-base & BGE-M3 & Qwen3-0.6B & GTE-base & Arctic-L & LaBSE\\
\midrule
\emph{Multi-EuP\dg}\\
Cosine & 24.1 & 20.3 & 39.9 & 31.4 & 38.9 & 44.3 & 19.1\\
\addlinespace[1pt]
Partition-merge & 23.4 & 20.3 & 31.6 & 25.4 & 30.9 & 34.8 & 17.6\\
Z-score merge & 27.9 & 24.4 & 39.9 & 33.3 & 38.8 & 44.9 & 18.1\\
Quota merge & 28.6 & 24.5 & 35.5 & 29.6 & 34.6 & 40.2 & 17.3\\
\addlinespace[1pt]
Mean removal & 37.5 & 30.9 & 40.0 & 34.0 & 39.4 & 45.6 & 22.6\\
SHIFT & 32.3 & 28.2 & 40.4 & 32.9 & 39.1 & 45.8 & 20.3\\
Steering & 29.5 & 25.9 & 40.0 & 32.9 & 38.9 & 45.2 & 19.1\\
LEACE & 33.5 & 27.6 & 40.2 & 33.6 & 39.4 & 45.6 & 22.9\\
CSLS & 28.0 & 22.2 & 41.9 & 32.8 & 41.5 & 46.0 & 23.9\\
LangSAE & 25.4 & -- & -- & -- & -- & -- & --\\
Best correction & {\scriptsize MeanRem 0.75} & {\scriptsize MeanRem 0.75} & {\scriptsize CSLS 500} & {\scriptsize MeanRem 0.75} & {\scriptsize CSLS 500} & {\scriptsize MeanRem 0.75} & {\scriptsize CSLS 500}\\
\midrule
\emph{Multi-EuP-23\dg}\\
Cosine & 34.3 & 26.3 & 46.9 & 37.2 & 45.7 & 51.7 & 22.7\\
\addlinespace[1pt]
Partition-merge & 31.2 & 25.9 & 35.7 & 29.1 & 34.8 & 40.0 & 20.8\\
Z-score merge & 42.6 & 34.3 & 46.1 & 38.6 & 45.4 & 52.2 & 22.1\\
Quota merge & 39.4 & 32.6 & 42.1 & 35.3 & 41.0 & 47.5 & 20.7\\
\addlinespace[1pt]
Mean removal & 45.9 & 37.7 & 47.4 & 40.2 & 46.7 & 53.2 & 28.2\\
SHIFT & 45.2 & 35.5 & 47.3 & 38.9 & 45.9 & 53.5 & 24.6\\
Steering & 41.7 & 32.5 & 47.1 & 38.9 & 45.7 & 52.9 & 22.8\\
LEACE & 44.2 & 34.5 & 47.3 & 39.8 & 46.3 & 53.2 & 28.2\\
CSLS & 36.6 & 28.4 & 48.5 & 38.5 & 47.9 & 53.1 & 28.6\\
LangSAE & 34.2 & -- & -- & -- & -- & -- & --\\
Best correction & {\scriptsize MeanRem 0.5} & {\scriptsize MeanRem 0.5} & {\scriptsize CSLS 1000} & {\scriptsize MeanRem 1.0} & {\scriptsize CSLS 500} & {\scriptsize SHIFT 1.5} & {\scriptsize LEACE}\\
\midrule
\emph{MIRACL-Mix}\\
Cosine & 85.3 & 80.9 & 84.5 & 76.0 & 79.7 & 83.0 & 29.4\\
\addlinespace[1pt]
Partition-merge & 71.9 & 66.6 & 72.0 & 60.6 & 67.3 & 69.4 & 23.1\\
Z-score merge & 75.3 & 69.0 & 81.2 & 67.1 & 76.0 & 76.7 & 25.1\\
Quota merge & 79.1 & 73.8 & 79.1 & 68.1 & 73.8 & 77.0 & 25.6\\
\addlinespace[1pt]
Mean removal & 85.1 & 80.8 & 84.6 & 75.9 & 79.5 & 82.5 & 30.0\\
SHIFT & 85.0 & 80.9 & 84.3 & 75.8 & 79.5 & 82.9 & 29.2\\
Steering & 85.0 & 80.4 & 84.2 & 76.0 & 79.6 & 82.8 & 28.7\\
LEACE & 84.2 & 80.1 & 84.0 & 75.0 & 79.6 & 82.4 & 33.2\\
CSLS & 85.0 & 80.2 & 83.5 & 75.7 & 79.0 & 81.9 & 36.4\\
LangSAE & 82.9 & -- & -- & -- & -- & -- & --\\
Best correction & {\scriptsize SHIFT 1.5} & {\scriptsize SHIFT 1.5} & {\scriptsize MeanRem 1.5} & {\scriptsize CSLS 10} & {\scriptsize MeanRem 1.5} & {\scriptsize Steer 0.05} & {\scriptsize CSLS 10}\\
\bottomrule
\end{tabular}
\caption{nDCG@20 of every method, continued. LangSAE was trained on text that includes MIRACL, so it cannot be the best correction on MIRACL-Mix.}
\label{tab:scores2}
\end{table*}
\begin{table*}[p]
\centering\footnotesize
\setlength{\tabcolsep}{4pt}
\resizebox{\textwidth}{!}{%
\begin{tabular}{@{}lrrrrrr@{}}
\toprule
 & & & \multicolumn{2}{c}{One copy, query's language} & \multicolumn{2}{c}{One copy, other language}\\
\cmidrule(lr){4-5}\cmidrule(l){6-7}
Encoder & All copies & One, random & All languages & Two languages & All languages & Two languages\\
\midrule
\emph{Belebele}\\
mE5-large & $+24.3$\ci{23.1, 25.5} & $+15.9$\ci{15.2, 16.7} & $-3.2$\ci{-3.9, -2.6} & $-1.1$\ci{-1.3, -0.9} & $+18.0$\ci{17.2, 18.8} & $+24.7$\ci{23.6, 25.8}\\
mE5-base & $+23.7$\ci{22.7, 24.6} & $+14.3$\ci{13.7, 14.9} & $-3.9$\ci{-4.6, -3.3} & $-1.3$\ci{-1.5, -1.1} & $+16.3$\ci{15.6, 16.9} & $+25.4$\ci{24.5, 26.3}\\
BGE-M3 & $+0.8$\ci{0.7, 0.9} & $-0.5$\ci{-0.6, -0.5} & $-0.9$\ci{-1.2, -0.8} & $-0.5$\ci{-0.5, -0.4} & $-0.5$\ci{-0.6, -0.4} & $+0.2$\ci{0.1, 0.2}\\
Qwen3-0.6B & $+2.1$\ci{1.9, 2.3} & $+0.1$\ci{0.0, 0.2} & $-1.9$\ci{-2.3, -1.6} & $-0.8$\ci{-1.0, -0.7} & $+0.4$\ci{0.3, 0.5} & $+2.0$\ci{1.8, 2.3}\\
GTE-base & $+0.7$\ci{0.6, 0.8} & $-0.7$\ci{-0.8, -0.6} & $-1.2$\ci{-1.4, -1.0} & $-0.5$\ci{-0.6, -0.5} & $-0.6$\ci{-0.7, -0.5} & $+0.0$\ci{-0.0, 0.1}\\
Arctic-L & $+1.8$\ci{1.6, 2.0} & $-0.0$\ci{-0.1, 0.1} & $-1.6$\ci{-1.8, -1.3} & $-0.6$\ci{-0.8, -0.5} & $+0.1$\ci{0.0, 0.2} & $+1.5$\ci{1.4, 1.7}\\
LaBSE & $+5.1$\ci{4.7, 5.6} & $+1.2$\ci{1.1, 1.4} & $-0.1$\ci{-0.3, 0.1} & $+0.0$\ci{-0.1, 0.2} & $+1.4$\ci{1.2, 1.6} & $+2.7$\ci{2.5, 2.9}\\
\midrule
\emph{XQuAD-R}\\
mE5-large & $+23.3$\ci{22.4, 24.1} & $+13.9$\ci{13.4, 14.4} & $-7.3$\ci{-8.0, -6.6} & $-2.4$\ci{-2.7, -2.2} & $+16.0$\ci{15.4, 16.6} & $+24.8$\ci{24.1, 25.5}\\
mE5-base & $+23.8$\ci{23.0, 24.6} & $+13.3$\ci{12.9, 13.8} & $-8.0$\ci{-8.7, -7.3} & $-2.7$\ci{-2.9, -2.5} & $+15.5$\ci{15.0, 16.0} & $+26.2$\ci{25.6, 26.9}\\
BGE-M3 & $+3.4$\ci{3.1, 3.7} & $+0.2$\ci{-0.0, 0.3} & $-4.1$\ci{-4.5, -3.7} & $-1.6$\ci{-1.8, -1.5} & $+0.6$\ci{0.4, 0.8} & $+2.7$\ci{2.4, 3.0}\\
Qwen3-0.6B & $+6.7$\ci{6.3, 7.1} & $+1.8$\ci{1.5, 2.0} & $-5.6$\ci{-6.1, -5.2} & $-2.3$\ci{-2.5, -2.1} & $+2.5$\ci{2.2, 2.7} & $+6.5$\ci{6.2, 6.9}\\
GTE-base & $+3.4$\ci{3.1, 3.7} & $-0.1$\ci{-0.3, 0.0} & $-4.6$\ci{-4.9, -4.2} & $-2.0$\ci{-2.1, -1.8} & $+0.3$\ci{0.1, 0.5} & $+2.7$\ci{2.4, 2.9}\\
Arctic-L & $+5.4$\ci{5.0, 5.8} & $+1.4$\ci{1.2, 1.6} & $-5.4$\ci{-5.9, -4.9} & $-2.1$\ci{-2.3, -1.9} & $+2.1$\ci{1.8, 2.3} & $+5.3$\ci{4.9, 5.7}\\
LaBSE & $+4.0$\ci{3.7, 4.2} & $+0.5$\ci{0.3, 0.6} & $-2.5$\ci{-2.8, -2.3} & $-1.3$\ci{-1.4, -1.1} & $+0.8$\ci{0.6, 0.9} & $+3.3$\ci{3.1, 3.4}\\
\bottomrule
\end{tabular}}
\caption{Partition-merge minus cosine (nDCG@20 points, 95\% interval) in the copy-removal tests. All languages: the candidates keep every language of the pool. Two languages: they keep the query's language and one other.}
\label{tab:removal1}
\end{table*}
\begin{table*}[p]
\centering\footnotesize
\setlength{\tabcolsep}{2pt}
\resizebox{\textwidth}{!}{%
\begin{tabular}{@{}llrrrrr@{}}
\toprule
 & & \multicolumn{5}{c}{Relevant copies kept at random}\\
\cmidrule(l){3-7}
Encoder & Best correction & All & 5 & 3 & 2 & 1\\
\midrule
\emph{Belebele}\\
mE5-large & SHIFT & $+0.4$\ci{0.1, 0.6} & $-5.9$\ci{-6.3, -5.6} & $-10.4$\ci{-10.9, -9.9} & $-13.6$\ci{-14.2, -13.0} & $-18.2$\ci{-19.0, -17.4}\\
mE5-base & Mean removal & $+5.6$\ci{5.2, 6.1} & $+0.6$\ci{0.2, 1.0} & $-2.6$\ci{-3.1, -2.2} & $-4.7$\ci{-5.2, -4.2} & $-7.4$\ci{-8.1, -6.8}\\
BGE-M3 & CSLS & $-0.5$\ci{-0.8, -0.1} & $-1.4$\ci{-1.8, -1.1} & $-1.8$\ci{-2.2, -1.4} & $-2.0$\ci{-2.4, -1.5} & $-2.2$\ci{-2.6, -1.7}\\
Qwen3-0.6B & LEACE & $+0.6$\ci{0.4, 0.7} & $-0.9$\ci{-1.1, -0.8} & $-1.7$\ci{-1.9, -1.5} & $-2.3$\ci{-2.5, -2.0} & $-2.9$\ci{-3.2, -2.6}\\
GTE-base & CSLS & $-1.5$\ci{-2.0, -1.0} & $-2.6$\ci{-3.2, -2.0} & $-3.0$\ci{-3.7, -2.5} & $-3.3$\ci{-4.0, -2.7} & $-3.7$\ci{-4.4, -3.1}\\
Arctic-L & Mean removal & $-0.4$\ci{-0.9, 0.2} & $-1.8$\ci{-2.4, -1.2} & $-2.4$\ci{-3.1, -1.8} & $-2.9$\ci{-3.6, -2.3} & $-3.5$\ci{-4.1, -2.8}\\
LaBSE & CSLS & $-4.0$\ci{-4.7, -3.3} & $-6.6$\ci{-7.3, -5.9} & $-7.9$\ci{-8.6, -7.2} & $-8.8$\ci{-9.5, -8.1} & $-9.9$\ci{-10.6, -9.2}\\
\midrule
\emph{XQuAD-R}\\
mE5-large & Mean removal & $+2.4$\ci{1.9, 2.9} & $-4.5$\ci{-5.0, -4.0} & $-8.0$\ci{-8.5, -7.5} & $-10.2$\ci{-10.8, -9.6} & $-12.7$\ci{-13.4, -12.0}\\
mE5-base & Mean removal & $+3.0$\ci{2.5, 3.5} & $-3.4$\ci{-3.9, -2.9} & $-6.3$\ci{-6.9, -5.8} & $-8.0$\ci{-8.6, -7.4} & $-10.0$\ci{-10.6, -9.3}\\
BGE-M3 & CSLS & $+2.7$\ci{2.4, 3.1} & $+0.6$\ci{0.3, 0.9} & $-0.2$\ci{-0.5, 0.2} & $-0.5$\ci{-0.8, -0.2} & $-0.9$\ci{-1.3, -0.6}\\
Qwen3-0.6B & LEACE & $+3.7$\ci{3.4, 4.1} & $+0.6$\ci{0.3, 0.8} & $-0.6$\ci{-0.9, -0.3} & $-1.2$\ci{-1.4, -0.9} & $-1.9$\ci{-2.1, -1.6}\\
GTE-base & CSLS & $+2.6$\ci{2.2, 2.9} & $+0.1$\ci{-0.2, 0.5} & $-0.7$\ci{-1.0, -0.3} & $-1.1$\ci{-1.5, -0.8} & $-1.5$\ci{-1.8, -1.1}\\
Arctic-L & LEACE & $+3.9$\ci{3.5, 4.3} & $+1.2$\ci{0.9, 1.5} & $+0.2$\ci{-0.1, 0.5} & $-0.4$\ci{-0.7, -0.1} & $-0.9$\ci{-1.2, -0.7}\\
LaBSE & CSLS & $-0.7$\ci{-1.2, -0.3} & $-2.9$\ci{-3.4, -2.5} & $-3.7$\ci{-4.1, -3.2} & $-4.1$\ci{-4.5, -3.7} & $-4.5$\ci{-5.0, -4.1}\\
\bottomrule
\end{tabular}}
\caption{Partition-merge minus the best correction (nDCG@20 points, 95\% interval) as relevant copies are removed.}
\label{tab:removal2}
\end{table*}
\begin{table*}[p]
\centering\footnotesize
\setlength{\tabcolsep}{4pt}
\begin{tabular}{@{}lrrrrrrr@{}}
\toprule
Correction & mE5-large & mE5-base & BGE-M3 & Qwen3-0.6B & GTE-base & Arctic-L & LaBSE\\
\midrule
\emph{Belebele}\\
Mean removal & 77.7 / 83.0 & 70.7 / 76.5 & 85.5 / 86.3 & 85.7 / 85.9 & 86.0 / 86.0 & 85.6 / 85.8 & 68.1 / 67.9\\
SHIFT & 86.2 / 88.0 & 73.6 / 75.2 & 86.1 / 86.1 & 85.6 / 85.6 & 84.1 / 84.2 & 84.6 / 84.7 & 63.0 / 63.0\\
Steering & 75.5 / 80.1 & 66.7 / 73.4 & 85.5 / 86.0 & 84.4 / 84.7 & 83.5 / 84.2 & 82.6 / 83.9 & 62.8 / 62.8\\
CSLS & 61.3 / 66.2 & 55.8 / 60.4 & 84.3 / 87.2 & 81.3 / 84.9 & 83.3 / 86.3 & 80.6 / 85.7 & 66.0 / 68.8\\
\midrule
\emph{XQuAD-R}\\
Mean removal & 76.7 / 77.7 & 69.7 / 70.7 & 75.0 / 75.5 & 68.4 / 68.5 & 67.7 / 67.7 & 73.9 / 73.9 & 60.3 / 61.0\\
SHIFT & 75.4 / 76.6 & 69.3 / 69.3 & 75.2 / 75.2 & 68.0 / 68.0 & 66.8 / 66.8 & 73.5 / 73.5 & 61.0 / 61.0\\
Steering & 61.0 / 70.1 & 51.5 / 62.2 & 75.2 / 75.4 & 67.3 / 67.2 & 66.7 / 67.1 & 73.4 / 73.4 & 59.3 / 59.4\\
CSLS & 50.8 / 57.5 & 44.5 / 50.5 & 71.9 / 75.6 & 61.0 / 65.9 & 63.5 / 67.6 & 66.5 / 72.0 & 59.7 / 62.5\\
\midrule
\emph{MLQA-R\dg}\\
Mean removal & 53.1 / 54.9 & 46.5 / 48.4 & 50.6 / 50.7 & 49.7 / 49.8 & 45.3 / 45.4 & 52.3 / 52.4 & 29.2 / 30.4\\
SHIFT & 52.3 / 53.1 & 47.4 / 47.5 & 49.6 / 49.6 & 49.4 / 49.4 & 43.3 / 43.3 & 52.1 / 52.1 & 30.9 / 30.9\\
Steering & 33.7 / 47.3 & 28.5 / 42.4 & 49.1 / 49.7 & 48.9 / 49.5 & 42.5 / 43.4 & 50.8 / 51.7 & 27.6 / 28.3\\
CSLS & 38.8 / 40.4 & 36.3 / 37.5 & 52.1 / 53.3 & 48.8 / 50.3 & 44.8 / 46.1 & 50.3 / 52.3 & 33.1 / 33.7\\
\midrule
\emph{NeuCLIR\dg}\\
Mean removal & 48.2 / 48.2 & 41.5 / 43.1 & 43.4 / 43.4 & 47.4 / 48.2 & 47.3 / 47.3 & 53.2 / 53.2 & 28.3 / 28.8\\
SHIFT & 47.0 / 47.9 & 42.1 / 42.3 & 42.8 / 42.9 & 47.9 / 48.1 & 47.8 / 47.6 & 52.5 / 52.5 & 28.8 / 28.8\\
Steering & 41.1 / 43.6 & 38.2 / 39.6 & 42.0 / 42.3 & 49.8 / 49.6 & 47.5 / 47.9 & 53.1 / 53.1 & 27.4 / 28.1\\
CSLS & 41.1 / 42.4 & 37.4 / 38.2 & 42.1 / 45.3 & 43.8 / 46.1 & 45.8 / 47.4 & 48.8 / 51.2 & 28.6 / 29.7\\
\midrule
\emph{Multi-EuP\dg}\\
Mean removal & 35.5 / 37.5 & 28.1 / 30.9 & 39.7 / 40.0 & 33.9 / 34.0 & 39.3 / 39.4 & 45.4 / 45.6 & 22.6 / 22.6\\
SHIFT & 32.3 / 32.3 & 25.9 / 28.2 & 40.4 / 40.4 & 32.9 / 32.9 & 39.0 / 39.1 & 45.8 / 45.8 & 20.3 / 20.3\\
Steering & 22.2 / 29.5 & 13.6 / 25.9 & 39.3 / 40.0 & 32.8 / 32.9 & 38.2 / 38.9 & 45.0 / 45.2 & 18.6 / 19.1\\
CSLS & 26.0 / 28.0 & 20.4 / 22.2 & 40.0 / 41.9 & 29.4 / 32.8 & 40.2 / 41.5 & 43.1 / 46.0 & 22.8 / 23.9\\
\midrule
\emph{Multi-EuP-23\dg}\\
Mean removal & 42.1 / 45.9 & 33.3 / 37.7 & 46.8 / 47.4 & 40.2 / 40.2 & 46.5 / 46.7 & 53.1 / 53.2 & 28.2 / 28.2\\
SHIFT & 45.2 / 45.2 & 31.7 / 35.5 & 47.3 / 47.3 & 38.9 / 38.9 & 45.7 / 45.9 & 53.5 / 53.5 & 24.6 / 24.6\\
Steering & 31.4 / 41.7 & 16.5 / 32.5 & 46.3 / 47.1 & 38.7 / 38.9 & 45.1 / 45.7 & 52.8 / 52.9 & 22.5 / 22.8\\
CSLS & 34.6 / 36.6 & 26.4 / 28.4 & 46.9 / 48.5 & 34.6 / 38.5 & 46.1 / 47.9 & 50.4 / 53.1 & 27.0 / 28.6\\
\midrule
\emph{MIRACL-Mix}\\
Mean removal & 84.4 / 85.1 & 79.5 / 80.8 & 84.2 / 84.6 & 75.5 / 75.9 & 79.4 / 79.5 & 82.5 / 82.5 & 29.9 / 30.0\\
SHIFT & 84.7 / 85.0 & 80.7 / 80.9 & 83.9 / 84.3 & 75.0 / 75.8 & 79.6 / 79.5 & 82.5 / 82.9 & 27.7 / 29.2\\
Steering & 73.8 / 85.0 & 68.0 / 80.4 & 81.2 / 84.2 & 73.0 / 76.0 & 78.8 / 79.6 & 80.3 / 82.8 & 23.9 / 28.7\\
CSLS & 84.8 / 85.0 & 80.2 / 80.2 & 83.6 / 83.5 & 75.7 / 75.7 & 79.2 / 79.0 & 82.0 / 81.9 & 36.4 / 36.4\\
\bottomrule
\end{tabular}
\caption{nDCG@20 of each correction at its published setting / at the setting tuned on development queries. Published settings: mean removal $\lambda = 1$; SHIFT $\alpha = 0.6$ for mE5-large and 1 otherwise; steering $\alpha = 0.3$, inferred; CSLS $k = 10$.}
\label{tab:published}
\end{table*}
Tables~\ref{tab:scores1} and \ref{tab:scores2} list nDCG@20 for every method, encoder and pool. Tables~\ref{tab:removal1} and \ref{tab:removal2} list the copy-removal results behind Figure~\ref{fig:removal} with intervals.

\section{Reproducibility}
\label{app:repro}

\paragraph{Compute.} All runs used one NVIDIA RTX 5070 Ti with 16\,GB, PyTorch 2.11, Transformers 5.20 and Sentence-Transformers 5.1. Texts are truncated at 512 tokens. Encoders run in half precision (bfloat16 for Qwen3-0.6B, fp16 otherwise). Scoring one encoder on one pool takes between one and five minutes; encoding the 75,000 NeuCLIR documents takes between six and 38 minutes per encoder.

\paragraph{Checks.} A second implementation recomputed the scores of the first version from saved rankings. The faster evaluator used for all results in this paper reproduces its reference scores.

\paragraph{Licenses.} Belebele, XQuAD, LAReQA and FLORES-200 are under CC BY-SA 4.0, MLQA under CC BY-SA 3.0, MIRACL under Apache 2.0, and TED2020 under CC BY-NC-ND 4.0. Multi-EuP carries an Apache 2.0 tag, and its card states CC BY 4.0 for the text. The NeuCLIR documents are under ODC-BY, with the articles under their publishers' copyright, and NeuCLIRBench is under CC BY 4.0. mE5, BGE-M3, SHIFT and the LangSAE reproduction are under the MIT license, and the other encoders under Apache 2.0. We will release code, protocols with dated amendments, identifiers, splits and relevance pairs, but no texts.

\end{document}